\pdfoutput=1
\documentclass[sigconf]{acmart}

\usepackage{listings}
\usepackage{multirow} 
\usepackage{xurl} 
\setcopyright{none}
\renewcommand\footnotetextcopyrightpermission[1]{}
\acmConference[HRI '27]{ACM/IEEE International Conference on Human-Robot Interaction}{March 8--12, 2027}{Santa Clara, CA, USA}
\newcommand{\zenodoDOI}{10.5281/zenodo.24808973}

\begin{document}

\title{EMG-Robust: A Lightweight Stress-Testing Toolkit for EMG-Based Human-Robot Interfaces}

\author{Shahriar M. Sakib}
\orcid{0009-0009-1021-5762}
\email{ssaki004@ucr.edu}
\affiliation{%
  \institution{University of California, Riverside}
  \city{Riverside}
  \state{California}
  \country{USA}}

\author{Khandaker Nusaiba Hafiz}
\orcid{0009-0006-0908-4687}
\email{nusaiba.hafiz@email.ucr.edu}
\affiliation{%
  \institution{University of California, Riverside}
  \city{Riverside}
  \state{California}
  \country{USA}}

\renewcommand{\shortauthors}{Sakib and Hafiz}

\begin{abstract}
Surface electromyography (EMG) is increasingly used to infer human intent for prostheses, wearable robots, and other human robot interfaces, yet EMG models are usually evaluated on clean benchmark recordings that do not reflect signal degradation in deployment. We present EMG Robust, a lightweight toolkit for stress testing EMG pose estimation models. Models connect through a small adapter, and the toolkit applies four controlled perturbations, additive noise, channel dropout, amplitude scaling, and temporal shift, at three severity levels, repeats stochastic perturbations across fixed seeds, and generates reproducible robustness tables and heatmaps. We evaluate it on two released emg2pose baselines, NeuroPose and vemg2pose, using two unseen users. Severe noise increased NeuroPose landmark error by up to 51\%, while vemg2pose was less sensitive to noise but over twice as sensitive to temporal shift, which misaligns signal and target, reaching 21\%. Channel dropout also caused substantial, channel dependent degradation. These results show that models ranked by clean accuracy can exhibit different failure profiles. The open source toolkit, which also supports single channel dropout, per channel gain, and combined faults, helps HRI researchers screen EMG models offline for such vulnerabilities before closed loop testing with a robot.
\end{abstract}



\maketitle

\section{Introduction}
\begin{figure*}[t]
  \centering
  \includegraphics[width=0.92\textwidth]{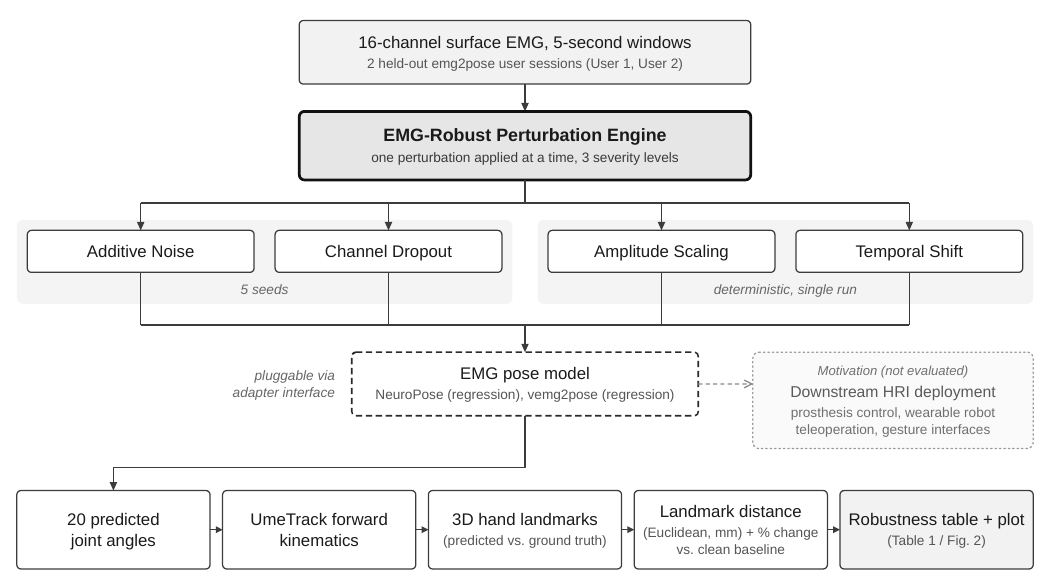}
  \caption{EMG-Robust pipeline. The pose model (dashed) is swappable through an adapter; the dotted box on the right is the motivating HRI use and is not part of the evaluation.}
  \Description{Flowchart. Sixteen channel surface EMG in five second windows from two held out emg2pose users enters the EMG-Robust perturbation engine, which branches into additive noise and channel dropout (five seeds) and amplitude scaling and temporal shift (deterministic). The branches feed a dashed, swappable EMG pose model box (NeuroPose and vemg2pose, both regression), followed by 20 predicted joint angles, UmeTrack forward kinematics, 3D hand landmarks, landmark distance with percent change versus the clean baseline, and the robustness table and plot. A dotted side box lists downstream HRI uses as motivation only.}
  \label{fig:pipeline}
\end{figure*}

Surface EMG is an attractive input for human-robot interaction because it measures the muscle activity that precedes a movement. An armband on the forearm can give a robot the user's intended hand pose earlier than a camera and without line of sight, which is why EMG has long been used to control prostheses and robotic arms~\cite{lopez2009,farrell2007} and why it suits teleoperating robot hands or sending gestures to a collaborative robot. Large public datasets such as emg2pose~\cite{salter2024} now make it straightforward to train models that map raw EMG to full hand pose. In teleoperation or shared control, that estimated pose is retargeted into commands for a robot hand or gripper, so any error in the estimate becomes an error in what the robot does.

Reported accuracy on these benchmarks, however, comes from recordings made under favorable conditions: well seated electrodes, bounded sessions, and a participant who is not also operating a robot. Practical EMG systems see a different signal~\cite{zhang2015}. Cable motion, nearby equipment, and poor skin contact add noise~\cite{deluca2010,boyer2023}; sweat, long wear, or a lifted electrode can corrupt or remove a channel~\cite{huang2010,lopez2009}; putting the armband back on, or letting it slide, changes electrode contact and therefore signal amplitude~\cite{hargrove2008,wang2024,sousa2023}; and in closed loop control, delay between intent and response affects how controllable the system feels~\cite{farrell2007}. These failures are familiar, but there is no simple, reusable way to inject them into an existing EMG model and get a reproducible robustness report before it is connected to a robot.

We present EMG-Robust, a lightweight toolkit that does this (Fig.~\ref{fig:pipeline}). It wraps a model in a small adapter, applies four parameterized perturbations at graded severity, and reports the change in the model's own pose metric as a table and a heatmap. The contribution is the toolkit and its fixed protocol, not a new model. As a demonstration, we stress test two published emg2pose baselines, NeuroPose and vemg2pose, on two users held out from training, and show that they fail in different ways.

\section{Related Work}
\textbf{EMG robustness and sensor faults.} Huang et al.~\cite{huang2010} corrupted EMG with white noise, reduced magnitude, and disturbed channels to design a more robust interface. Later work added real time sensor fault detection~\cite{zhang2015}, tested an EMG controlled robotic arm under electrode disconnection and noise~\cite{lopez2009}, showed that electrode shift and limb position sharply reduce accuracy~\cite{hargrove2008,wang2024}, and tested five sEMG gesture classifiers under clipping and single channel dropout~\cite{zhang2026}. These studies report findings for gesture classification rather than a reusable tool, and none addresses continuous hand pose.

\textbf{Benchmarks and toolkits.} EMGBench~\cite{yang2024} measures generalization across subjects, sessions, and days, that is, natural distribution shift rather than controlled corruption at inference time. LibEMG~\cite{eddy2023} is a general open source library for myoelectric control. EMG-Robust is narrower: a failure injection and robustness reporting layer on top of existing models. Its protocol follows common corruption benchmarks for image classifiers~\cite{hendrycks2019}, which evaluate a fixed model under standardized corruptions at graded severity, adapted here to EMG.

\section{Dataset, Models, and Metric}
\textbf{Dataset.} We use emg2pose~\cite{salter2024}, a public dataset of 16 channel surface EMG recorded at 2\,kHz with motion capture hand pose as ground truth. Its models output a full hand pose at every time step, and its released checkpoints let us test models we did not train. We evaluate two participants, each represented by a session that the dataset metadata marks as held out from training. User~1 (U1) is the official mini subset (about 600\,MB): 30 files covering 15 hand pose stages for each hand, split into 406 nonoverlapping 5\,s windows. User~2 (U2) is a session from a second participant, with 34 files split the same way into 472 windows.

\textbf{Models.} We test two baselines released with emg2pose, both in the regression configuration, so the prediction depends only on the EMG and no ground truth initial pose is given. NeuroPose is a convolutional encoder and decoder that treats the EMG window as a two dimensional signal over time and channel and predicts 20 joint angles per time step. vemg2pose, the emg2pose authors' own baseline, downsamples the EMG from 2\,kHz to 50\,Hz with a causal strided convolutional featurizer and uses an LSTM decoder that autoregressively predicts joint angular velocities, which are integrated to give the next joint angles. We use the released checkpoints without fine tuning.

\textbf{Metric.} Following emg2pose, we report landmark distance, the mean Euclidean distance in millimeters between predicted and ground truth hand landmarks, after converting both sets of joint angles to 3D positions with forward kinematics over the UmeTrack hand model~\cite{han2022}:
\begin{align}
  \hat{\mathbf{p}}_{t,l} &= \mathrm{FK}_l(\hat{\boldsymbol{\theta}}_t), \qquad \mathbf{p}_{t,l} = \mathrm{FK}_l(\boldsymbol{\theta}_t),\\
  D &= \frac{1}{|\Omega|} \sum_{(t,l) \in \Omega} \bigl\lVert \hat{\mathbf{p}}_{t,l} - \mathbf{p}_{t,l} \bigr\rVert_2 ,
\end{align}
where $\Omega$ is the set of valid time and landmark pairs: time points whose ground truth inverse kinematics failed are masked (84\% of U1 and 93\% of U2 time points remain), and no window is discarded. We use the emg2pose implementation, so clean scores are comparable to its original evaluation. The change relative to clean input,
\begin{equation}
  \Delta D(\%) = 100 \times \frac{D_{\text{perturbed}} - D_{\text{clean}}}{D_{\text{clean}}},
\end{equation}
is computed for every run against the clean score of the same model and user and then averaged over seeds.

\section{Toolkit Design and Usage}
EMG-Robust has four parts (Fig.~\ref{fig:pipeline}). A \textbf{model adapter} wraps an existing model so that it takes a window of raw EMG and returns joint angles. The \textbf{perturbation engine} applies exactly one operator from Section~\ref{sec:perturbations} to each window before it reaches the model, at a chosen severity and seed, so every change in the output has a single cause. The \textbf{evaluator} runs the evaluation set for each configuration and writes one CSV row per run with the landmark distance, the seed, and any dropped channels. The \textbf{report generator} reads those files, computes the change against each model and user's own clean run, and writes Table~\ref{tab:robustness}, Fig.~\ref{fig:heatmap}, and a summary file.

Listing~\ref{lst:sweep} shows the sweep loop. Only the adapter depends on NeuroPose or vemg2pose, so switching models changes a single line. A model with a different output, such as a gesture classifier, would supply its own metric.

\begin{lstlisting}[language=Python, float=t, caption={The sweep loop, condensed from \texttt{run\_sweep()} in \texttt{emg\_robust/sweep.py}; function and argument names match the released code.}, label={lst:sweep}]
adapter = load_model("neuropose", ckpt_dir)   # adapter.py
loader = build_loader(session_dir)            # sweep.py
# 36 perturbed configurations (dicts) per model and user
for cfg in build_configs():
  perturb_fn, dropped = make_perturbation(
      cfg["perturbation"], cfg["value"], cfg["seed"])
  landmark_mm, fingertip_mm = evaluate(loader, adapter, perturb_fn)
  # ... append one row to results/*.csv
\end{lstlisting}

\section{Perturbations and Evaluation Protocol}
\label{sec:perturbations}
Each operator acts on the raw EMG window $X = \{x_c[t]\}$, $c = 1,\dots,C$, $C = 16$, before it reaches the model, at three severity levels: mild, moderate, and severe.

\emph{Additive noise} ($\alpha = 0.1, 0.3, 0.6$) adds Gaussian noise scaled to each channel,
\begin{equation}
  \tilde{x}_c[t] = x_c[t] + \alpha\,\sigma_c\,\epsilon_{c,t}, \qquad \epsilon_{c,t} \sim \mathcal{N}(0,1),
\end{equation}
where $\sigma_c$ is the standard deviation of channel $c$ within the current 5\,s window. The levels correspond to about 20, 10.5, and 4.4\,dB SNR. We treat this as broadband sensor and environmental contamination, not movement artifact, which is concentrated at low frequencies~\cite{deluca2010,boyer2023}.

\emph{Channel dropout} ($k = 1, 2, 4$ of the 16 channels, chosen at random) sets channels to zero, which models complete loss of a channel, as when an electrode lifts off or a lead disconnects:
\begin{equation}
  \tilde{x}_c[t] = m_c\, x_c[t], \qquad m_c \in \{0,1\}, \qquad \textstyle\sum_{c=1}^{C} (1 - m_c) = k .
\end{equation}

\emph{Amplitude scaling} ($a = 0.75, 0.50, 0.25$, about $-2.5$, $-6.0$, and $-12.0$\,dB) multiplies every channel by the same gain, $\tilde{x}_c[t] = a\,x_c[t]$. It is a simplified proxy for the loss of amplitude that follows poorer skin contact, rising impedance, or a shifted electrode~\cite{sousa2023,hargrove2008}; a real shift can also change which muscles each electrode picks up, which a single gain does not capture.

\emph{Temporal shift} ($\tau = 20, 50, 100$\,ms) delays the EMG relative to the pose target within the window, padding with zeros: $\tilde{x}_c[t] = x_c[t - \Delta]$ with $\Delta = \mathrm{round}(f_s \tau)$, that is, 40, 100, and 200 samples at $f_s = 2$\,kHz. It models signal--target misalignment in recorded data; it is not closed loop controller latency, which would delay the robot command instead. vemg2pose treats the first 895\,ms of each window as unscored context, so the padding never reaches its scored span. For NeuroPose, shifting in the real preceding EMG instead changes the severe increase by at most 0.6 points (8.7\% to 8.1\% for U1).

\textbf{Choice of severity levels.} The levels form a deliberately broad stress scale, not an estimate of how often each failure occurs. They lie within ranges already studied for EMG: Huang et al.~\cite{huang2010} tested white noise from 20\,dB down to 0\,dB, magnitude decreases from 10\% to 95\%, and up to four simultaneously disturbed channels. For timing, published upper limb electromechanical delays are mostly 10 to 30\,ms~\cite{johns2016}, so 20\,ms stays within physiological alignment uncertainty, while 100\,ms is a deliberately large misalignment, comparable to delays known to degrade myoelectric control~\cite{farrell2007,smith2011}.

\textbf{Evaluation protocol.} Noise and dropout are stochastic, so each runs at five seeds (0 to 4), and we report the mean and standard deviation across seeds; amplitude scaling and temporal shift are deterministic and run once. Including the clean run, this gives 37 runs per model and user, or 148 in total. Landmark distance is averaged per batch, weighted by batch size. Only the incomplete last window of each file (3.5--3.8\% of samples) is left out, and every run of both models uses the same windows and mask. Each window is predicted independently: vemg2pose's LSTM state is reset at every forward pass, and every window starts from a zero pose. Dropout channels depend only on the seed, so they are identical for every model and user and comparisons are paired; at the mild level, seeds 0 and 2 both drop channel 13, leaving four distinct sets. U2 was chosen by a fixed rule in the released code: the first held out user session in the emg2pose archive other than U1's.

\textbf{Use of generative AI.} We used generative AI to help clean and debug the toolkit code, assist with creating Fig. 1, and improve the paper’s wording. The authors designed the study, ran all experiments, wrote and reviewed the code, and verified every reported result against the raw output files.

\section{Results}
\begin{figure}[t]
  \centering
  \includegraphics[width=\columnwidth]{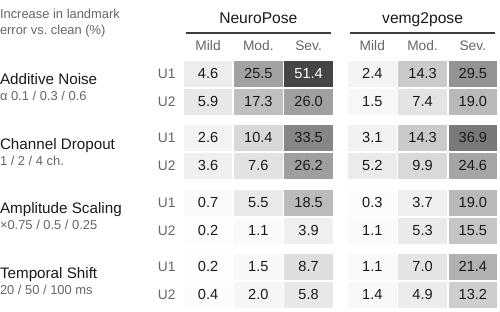}
  \caption{Increase in landmark error (\%) relative to each user and model's clean baseline (darker = larger). Rows: perturbation, with its swept parameter, and held out user; columns: model and severity. Noise std is $\alpha\,\sigma_c$, where $\sigma_c$ is the standard deviation of channel $c$ within the 5 s window. Noise and dropout cells average 5 seeds; at mild dropout two seeds drop the same channel, leaving 4 distinct channel sets.}
  \Description{Grayscale heatmap of the percent increase in landmark error. Rows are 4 perturbations (additive noise, channel dropout, amplitude scaling, temporal shift), each split by 2 users; columns are 2 models (NeuroPose, vemg2pose), each at 3 severity levels. Darker cells are larger increases; the largest is 51.4\% (NeuroPose, U1, additive noise, severe).}
  \label{fig:heatmap}
\end{figure}

Table~\ref{tab:robustness} gives the clean and severe level errors, and Fig.~\ref{fig:heatmap} shows the change for all 48 conditions. vemg2pose starts from a lower clean error for both users.

\begin{table}[t]
\caption{Landmark error (mm) on clean input and at the \emph{severe} level of each perturbation. Noise and dropout: mean\,$\pm$\,SD over 5 seeds; amplitude scaling and temporal shift are deterministic.}
\label{tab:robustness}
\small\centering
\setlength{\tabcolsep}{3.3pt}
\begin{tabular}{@{}l c r r@{\,$\pm$\,}l r@{\,$\pm$\,}l r r@{}}
\toprule
 & & & \multicolumn{6}{c}{Severe perturbation} \\
\cmidrule(l{2pt}){4-9}
Model & User & Clean & \multicolumn{2}{c}{Noise} & \multicolumn{2}{c}{Dropout} & Amp. & Shift \\
\midrule
\multirow{2}{*}{NeuroPose} & U1 & 18.95 & 28.68 & 0.02 & 25.28 & 1.34 & 22.45 & 20.59 \\
 & U2 & 20.16 & 25.41 & 0.06 & 25.45 & 1.22 & 20.95 & 21.33 \\
\addlinespace[2pt]
\multirow{2}{*}{vemg2pose} & U1 & 16.56 & 21.45 & 0.08 & 22.66 & 1.29 & 19.71 & 20.10 \\
 & U2 & 18.63 & 22.16 & 0.06 & 23.20 & 1.33 & 21.52 & 21.08 \\
\bottomrule
\end{tabular}
\end{table}

\textbf{Noise and dropout dominate.} At the severe level, noise and dropout were the two most damaging perturbations for every model and user. Noise hurt NeuroPose most, raising its error by 51.4\% for U1 against 29.5\% for vemg2pose. Dropout was the most damaging perturbation for vemg2pose, and for NeuroPose it was second to noise for U1 and level with it for U2. Mild perturbations of any type changed the error by less than 6\%.

\textbf{Dropout sensitivity depends on which channels fail.} Noise results were almost identical across seeds (SD below 0.1\,mm), because every window receives its own noise draw, while dropout varied far more (SD up to 1.5\,mm). For U1, losing channels 7 and 8 raised the error by 23.5\% (NeuroPose) and 30.2\% (vemg2pose), against 4.3\% and 8.3\% for channels 1 and 12. Among the five sets of four channels tested at the severe level, the most harmful was the same for both models but differed between users.

\textbf{The models fail differently.} Amplitude scaling and temporal shift were milder overall but separated the models. Severe temporal shift raised vemg2pose's error by 21.4\% (U1) and 13.2\% (U2), more than twice NeuroPose's 8.7\% and 5.8\%. Severe amplitude scaling split the models for U2 (3.9\% for NeuroPose and 15.5\% for vemg2pose), enough that NeuroPose's absolute error fell below vemg2pose's despite its worse clean score. NeuroPose's batch normalization may partly absorb a global gain change, and its roughly 320 fold temporal downsampling may tolerate small misalignments, whereas vemg2pose integrates predicted velocities over time, which may make it more sensitive to misalignment; these explanations are hypotheses, as we did not isolate the cause.

\textbf{Extended perturbations.} The released toolkit adds single channel dropout, per channel gain $\tilde{x}_c[t] = g_c\,x_c[t]$ with $g_c \sim \mathcal{U}(a, 1)$, and combined faults. Losing a single electrode changed error by $-0.5$\% to $+14.5$\%, and the most harmful channels differed by model and user (U1: channels 8, 9, 7 for NeuroPose; 3, 4, 2 for vemg2pose). Moderate noise combined with two channel dropout gave 0.86 to 1.10 times the sum of the separate effects, so single fault profiles were a first order estimate in this setting. Per channel gain with $a = 0.25$ raised NeuroPose's U2 error by $11.2 \pm 2.4$\%, against 3.9\% under uniform $\times 0.25$, reversing the U2 amplitude ranking of the two models (vemg2pose: $9.1 \pm 2.2$\%).

\section{Discussion and Limitations}
\textbf{Using the report.} A robustness profile supports three screening decisions. \emph{Choosing a model:} with these profiles, vemg2pose is preferable where additive noise is the main concern and NeuroPose where signal--target misalignment dominates. \emph{Checking electrodes:} the single channel sweep ranks electrodes by how much losing them hurts, so for U1 a fitting check would start with channels 8 and 9 for NeuroPose or 3 and 4 for vemg2pose; because the ranking changes between users, it argues for a short per user check. \emph{Planning closed loop tests:} because the sweep runs offline on recorded sessions, a team can build this profile for a new model or user before any robot trials, and the conditions that degrade a model offline are the first ones worth testing with the robot. These are offline sensitivity results, not evidence about robot task performance, usability, or safety; we did not connect either model to a robot.

\textbf{Limitations.} Two users and two models show that the toolkit separates models and users, but cannot rank models in general, and rankings may not transfer across hand sizes or electrode placements. Seed to seed spread reflects which channels or noise draws were chosen, not variation between people. White noise is not motion artifact, uniform gain is not electrode shift, and temporal shift is not closed loop latency; combined faults were tested for one pair at one severity. Band limited artifact noise, more users and models, and closed loop validation remain future work; extending the sweep to the full emg2pose release only requires pointing the evaluator at other session files.

\section{Conclusion}
EMG-Robust stress tests EMG hand pose models under controlled perturbations before closed loop testing with a robot. On two emg2pose baselines and two held out users, it showed that noise and channel loss dominate, that dropout damage depends on which channels fail, and that models ranked by clean accuracy fail in different ways.

\section*{Code Package and Availability}
\textbf{Software artifact.} The code is available at \url{https://github.com/Shahriarmsakib/emg-robust-toolkit} and archived on Zenodo (\href{https://doi.org/\zenodoDOI}{doi:\zenodoDOI}). It contains the \texttt{emg\_robust} package, \path{scripts/run_sweep.py} and \path{scripts/make_report.py}, all result CSV files, tests, and a demo notebook that needs no download. A new model needs only an adapter with one method, \texttt{predict(batch)}, returning predictions, targets, and a validity mask. \path{make_report.py} regenerates Table~\ref{tab:robustness} and Fig.~\ref{fig:heatmap} from the CSV files without the dataset or a GPU. The full sweep downloads the emg2pose code, data, and checkpoints from their original sources (about 2.5\,GB in total) and takes 4 to 12 minutes per model and user on a laptop CPU with at most 2.1\,GB of memory; rerun from a clean environment, it reproduced all 148 runs to within $3.4 \times 10^{-6}$\,mm.

\textbf{License and responsible use.} The toolkit is MIT licensed; the emg2pose code, data, and checkpoints (CC BY-NC-SA 4.0) and UmeTrack (CC BY-NC 4.0) keep their noncommercial terms. EMG-Robust scores describe offline degradation on recorded data and are not a safety certification. We will respond to issues and accept adapter contributions through pull requests.

\bibliographystyle{ACM-Reference-Format}
\bibliography{references}

\end{document}